\pdfoutput=1
\makeatletter\@ifundefined{ifanonymous}{\newif\ifanonymous\anonymousfalse}{}\makeatother
\documentclass[11pt,a4paper]{article}
\usepackage{amsthm}
\usepackage{labarxiv}
\renewcommand{\doi}[1]{\href{https://doi.org/#1}{\nolinkurl{doi:#1}}}
\labauthors{\au{Haomin Luo}{1,2}, \au{Ersha Li}{2,3}}
\labaffils{\af{1}{University of Cambridge}, \af{2}{Models$^2$ AI Lab}, \af{3}{The Hong Kong University of Science and Technology}}
\labitems{%
  \lablinkitem{\faGithub}{https://github.com/hl682}{github.com/hl682}\labsep
  \labmailitem{hl682@cam.ac.uk}\labsep
  \labwebitem{https://www.models2.com}{models2.com}}
\labfootnote{\noindent\itshape Corresponding author: \href{mailto:hl682@cam.ac.uk}{\textcolor{labblue}{hl682@cam.ac.uk}}\\
  \noindent\upshape\textcopyright{} 2026 Models$^2$. All rights reserved.}
\labacknowledgments{%
  This research is funded by Models$^2$ AI and receives funding from the
  Shanghai Municipal \mbox{Government}, the Jiaxing Municipal Government, the Xuhui
  District Government of Shanghai, and the Xiuzhou District Government of Jiaxing.
  The research is supported by the Model Speed Space Large Model Innovation
  Ecosystem Community and the Jiarongshe Artificial Intelligence Incubation Programme.}

\newtheorem{theorem}{Theorem}
\newtheorem{proposition}{Proposition}
\newtheorem{lemma}{Lemma}

\newcommand{\pos}[1]{[#1]_+}
\newcommand{\cost}{\mathcal{C}}
\newcommand{\poly}{\mathcal{P}}
\newcommand{\tube}{\mathcal{T}}
\newcommand{\info}{\mathcal{I}}
\newcommand{\E}{\mathbb{E}}

\labtitle{Viability Is Not Enough: Performance-Bounded Residual Safety Contracts for Cooperative Autonomous Storage}

\lababstract{%
Cooperative battery fleets sharing a distribution transformer must track fluctuating tariffs while honoring day-long commitments: refilling energy before midnight, delivering promised kilowatt-hours in strict windows, obeying shared feeder limits, and avoiding irreversible peak-demand spikes. Standard runtime safety filters check only whether today's action leaves \emph{some} physically valid future schedule---a viability test that ignores forced recovery cost. Across $1.26\times 10^6$ closed-loop runs audited in exact rational arithmetic, we show that viability-only safety backfires under persistent commitments, and introduce \emph{performance-bounded residual safety contracts} that jointly certify remaining feasibility and continuation cost. Four mechanisms govern closed-loop autonomy. First, asymmetric conversion losses make energy updates concave across zero power so averaging two safe schedules can overcharge a battery; fixing sign patterns restores convexity, and widening a 1D segment to a six-vertex simplex expands mean action width by $87.1\%$, reversing forecast-induced policy degradation and matching full-horizon MILP within $\$1.09$/day at $4.5\times$ lower tail latency while avoiding the $78.6\%$ stall rate of interior-point QPs. Second, worst-corner demand envelopes and linear secant majorants certify cost across local polytopes ($100\%$ chord retention at $20\%$ slack), holding $94.5\%$ availability within $\$0.11$/day of central MILP after $20\%$ hardware deratings where frozen initial sets lose up to $99.4\%$. Third, shrink-before-expand escrow with peak ledgers flips $-\$5.86$ of blind-swap losses into $+\$1{,}269$ net savings ($+\$3{,}723$ under shocks) with zero breaches. Fourth, because scalar summaries erase charging timing ($\ge\$0.65$ regret/order), solver-free water-filling with opportunity scoring captures $87\%\text{--}101\%$ of online-MILP service value at $22\times\text{--}29\times$ lower CPU while isolating a $\$13.8$/day cost gap to mid-day re-optimization.}

\labkeywords{runtime safety filters, performance-bounded safety contracts, safe reinforcement learning, cooperative autonomous storage, polytopic action representations, escrowed multi-agent coordination, online service admission}

\begin{document}
\makelabtitle

\section{Introduction}
\label{sec:intro}

Consider a neighborhood aggregator coordinating residential batteries behind a shared distribution transformer \citep{E4E01,E4E05}. Solving a coupled multi-building mixed-integer linear program (MILP) at every control step is computationally expensive, making fast neural policies wrapped in runtime safety filters---control barrier functions \citep{Ames2019ECC}, reachability and automaton shields \citep{Fisac2019TAC,E4CTRL03}, or predictive backup-trajectory projections \citep{E4CTRL02,Hsu2024SafetyFilter}---an attractive architecture. In memoryless or resettable control tasks, keeping each action inside a forward-invariant or viable set suffices. In cooperative energy storage, however, \emph{every control decision leaves behind irrevocable commitments across the remainder of the day}: energy discharged for afternoon arbitrage must be replenished before midnight, accepted grid-service orders lock in strict nonpositive delivery windows, shared transformer and ramp limits tighten over remaining hours, and a single fifteen-minute import spike permanently ratchets up the daily peak-demand charge \citep{E4P08}.

When runtime safety filters certify physical viability while ignoring the geometry and economic continuation cost of these inherited obligations, two transparent pitfalls show how easily local autonomy breaks down in closed loop.

\paragraph{Pitfall 1 (Averaging safe schedules breaches battery capacity, while narrow backup segments punish richer forecasts).}
Take a full $1\text{ kWh}$ battery with one-way efficiency $\eta_i=0.5$, midnight recovery target $0.99\text{ kWh}$, zero local load, and two three-hour schedules $p=(-0.2,-0.1,1.1998)\text{ kW}$ and $q=(-0.1,0.3998,0)\text{ kW}$. Both schedules obey power and energy limits at every hour and finish at $0.9999\le 1\text{ kWh}$. Yet because charging multiplies power by $0.5$ whereas discharging divides power by $0.5$, their $50\text{--}50$ convex combination $(-0.15,0.1499,0.5999)$ switches from discharging to charging in hour~2 and \emph{overcharges the battery to $1.0749>1\text{ kWh}$}. Unpartitioned convex-hull certificates are physically unsound across zero power. Conversely, if we guarantee soundness by restricting a neural policy to a narrow one-dimensional interpolation between two fixed-sign backup schedules, policy outputs pile up against segment endpoints \citep{E4P02}---so severely in our benchmarks that giving the policy \emph{full-day forecasts} increases realized operating cost by $+\$0.851$/day compared with a truncated $20$-step window.

\paragraph{Pitfall 2 (Locally safe quota swaps spike community peaks, mid-day faults collapse frozen sets, and scalar summaries erase timing).}
Even when every unit remains locally feasible, uncosted decentralization fails across agents and time. Two buildings trading shared transformer quota \citep{E4Escrow} can each lower their individual energy bill while simultaneously creating a new community import peak, causing $8{,}686$ locally feasible bilateral swaps to \emph{lose} money overall ($-\$5.86$). Likewise, flexibility envelopes frozen at the start of the day \citep{E4E01,E4E02,E4E07} lose up to $99.4\%$ of valid schedules once an unanticipated mid-day inverter or efficiency derating strikes. Finally, when an online flexibility order arrives, two residual states sharing the \emph{exact same} state of charge and total remaining charging quota can have opposite optimal admission decisions---incurring at least $\$0.647$ regret per order---simply because one state's charging headroom lies in cheap off-peak hours whereas the other's lies in expensive peak hours.

\begin{labfigure}[!htb]{Performance-bounded residual safety contract architecture. \textbf{(1)~Left:} Prefix-conditioned residual state $z_t$ carries active service deadlines, terminal recovery floors, remaining shared-row budgets, realized billing peak $P_{t-1}$, and the cross-zero concavity trap ($1.0749 > 1$). \textbf{(2)~Center:} Nested fixed-sign simplices $\mathcal{T}_2 \subseteq \mathcal{T}_6 \subseteq \mathcal{P}_s(z_t)$ expand usable local freedom without cross-sign infeasibility and pair with witnessed ($\exists$) Bellman filters and universal ($\forall$) secant-majorant cost contracts. \textbf{(3)~Right:} Shrink-before-expand escrowed quota swaps with merged community peak ledgers and solver-free time-resolved service admission preserve global invariants across updates.}{fig:arch}
\labincludegraphics[0.98\linewidth]{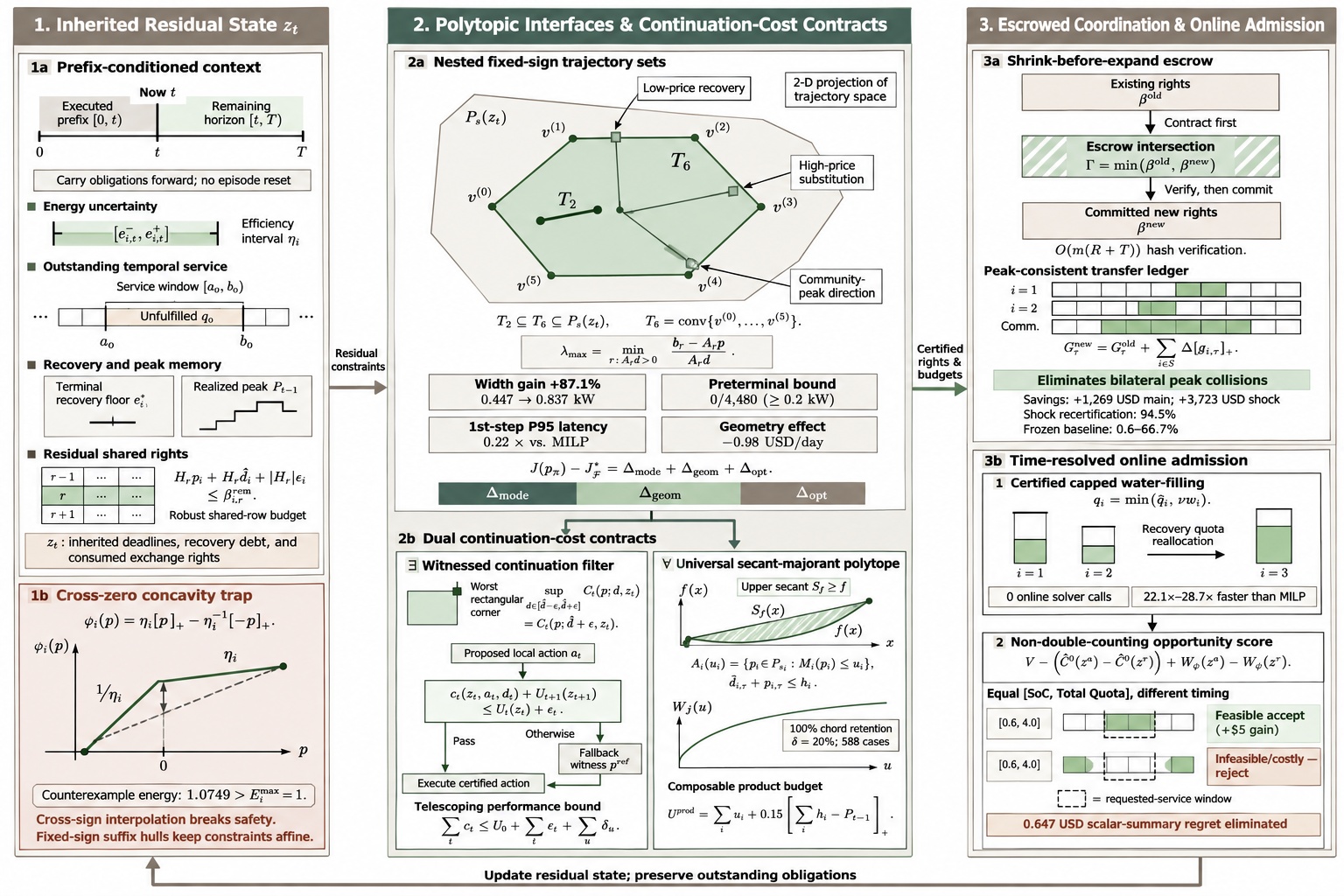}
\end{labfigure}

Motivated by these pitfalls, we develop a unified \emph{performance-bounded residual safety contract architecture} (Figure~\ref{fig:arch}) that elevates the prefix-conditioned residual state $z_t$ and jointly certifies remaining physical feasibility and continuation cost. Validated across $1.26\times 10^6$ closed-loop runs with independent exact rational (\texttt{fractions.Fraction}) physical audits, our contributions are threefold:
\begin{enumerate}
    \item \textbf{Fixed-Sign Six-Vertex Action Simplices (Sections~\ref{sec:interfaces}, \ref{sec:eval_geom}):} We prove fixed-sign hull and suffix soundness under bounded demand uncertainty (Proposition~\ref{prop:hull}), construct nested $K$-vertex simplices via closed-form directional ray clipping along economic arbitrage and peak-shaving directions, and establish an exact three-way decomposition into mode, geometry, and policy-optimization losses (Theorem~\ref{thm:decomp}). Empirically, widening from a 1D backup segment to $K=6$ expands path-mean action width by $+87.14\%$ ($0.447\to 0.837\text{ kW}$), reverses the full-observation cost penalty ($-\$0.983$/day geometry main effect, $p=0.002$), matches full-horizon MILP within $+\$1.09$/day at $0.222\times$ P95 first-step latency, and avoids the $78.56\%$ convergence stall rate of interior-point simplex QPs.
    \item \textbf{Witnessed ($\exists$) and Universal ($\forall$) Continuation-Cost Contracts (Sections~\ref{sec:contracts}, \ref{sec:eval_escrow}):} Exploiting worst-corner demand monotonicity (Lemma~\ref{lem:envelope}), we derive both a telescoping finite-horizon Bellman cost filter (Theorem~\ref{thm:budget}) and a solver-free secant-majorant local polytope with composable community-peak bounds (Proposition~\ref{prop:product}) and concave budget--width scaling (Theorem~\ref{thm:width}). Universal envelopes retain $100\%$ chord width at $20\%$ slack across $588$ scan cases, while online residual contracts sustain $94.5\%$ availability within $+\$0.111$/day of central residual MILP after $20\%$ mid-day capability faults (versus $0.6\%\text{--}66.7\%$ for frozen-$t_0$ flexibility sets).
    \item \textbf{Peak-Consistent Escrowed Coordination and Time-Resolved Admission (Sections~\ref{sec:coord}, \ref{sec:eval_admit}):} We couple two-phase shrink-before-expand intersection barriers with a merged community peak ledger ($+\$1{,}269.21$ nominal and $+\$3{,}722.56$ shock net savings, $0$ feeder violations), prove an exact $\$0.647$ admission regret lower bound for scalar state summaries (Proposition~\ref{prop:compression}), and benchmark zero-solver capped water-filling with non-double-counting opportunity scoring across five arrival regimes---capturing $87\%\text{--}101\%$ of online-MILP service value at $22.0\times\text{--}28.7\times$ lower CPU while isolating the remaining $\$13.81$/day net-return gap to mid-day trajectory re-optimization rather than admission gate error.
\end{enumerate}

\section{Related Work}
\label{sec:relwork}

\paragraph{Runtime Safety Filters, Shielding, and Compositional Contracts.}
Single- and multi-agent safety filters enforce recursive feasibility via predictive backup trajectories \citep{E4CTRL02,E4CTRL01,E4CTRL05,E4C5,E4C7} or formal assume--guarantee contracts \citep{E4C8,E4T01}. Recent analyses demonstrate that naively projecting actions onto a single backup plan induces severe boundary aliasing \citep{E4P02} and unmonitored recovery regret \citep{E4P03}. Whereas data-driven economic NMPC schemes tune cost and constraint parameters inside an online centralized solver \citep{E4P04}, our framework decouples closed-form local polytopic autonomy from explicit recursive continuation-cost budgets and audited contract transitions.

\paragraph{Hard-Constrained Neural Layers and Storage Flexibility Aggregation.}
Differentiable convex optimization layers such as \textsc{OptNet} \citep{E4L01} and \textsc{PROF} \citep{E4P10}, along with completion-and-correction layers such as \textsc{DC3} \citep{Donti2021DC3}, enforce polytopic constraints through embedded iterative solvers. By contrast, vertex and gauge maps \citep{E4L02,E4L03,E4L04,E4L05,E4L06} map neural outputs directly onto convex polytopes or balls in closed form. Conditioning vertex simplices on fixed future sign patterns simultaneously avoids cross-zero energy infeasibility and eliminates online QP solver stalls under strict step budgets. Within distributed energy storage aggregation, dynamic recovery envelopes \citep{E4E01}, multistage rectangular and causal-affine inner boxes \citep{E4E02}, and Minkowski vertex hulls \citep{E4E07} characterize physically feasible power flexibility; we extend live residual re-certification with affine secant cost majorants, two-phase numeric escrow invariants \citep{E4Escrow}, and bid-price-inspired \citep{E4L07} time-resolved service admission.

\section{Residual Storage Problem and Prefix-Conditioned State}
\label{sec:model}

We consider $N$ cooperative battery systems $i\in\{1,\dots,N\}$ operating across discrete intervals $\tau\in\{0,\dots,T-1\}$ of duration $\Delta=1\text{ h}$ ($T=24\text{ h}$). Taking positive power $p_{i,\tau}>0$ as charging, subject to inverter ratings $p_{i,\tau}\in[-P_i,P_i]$, energy capacity bounds $e_{i,\tau}\in[0,E_i^{\max}]$, and one-way conversion efficiency $\eta_i\in(0,1]$ (round-trip efficiency $\rho_i=\eta_i^2$), stored energy evolves according to
\begin{equation}
e_{i,\tau+1}=e_{i,\tau}+\Delta\phi_i(p_{i,\tau}), \qquad
\phi_i(p)=\eta_i\pos{p}-\eta_i^{-1}\pos{-p},
\label{eq:energy}
\end{equation}
where $\pos{x}=\max(x,0)$. Every unit must satisfy a terminal energy-recovery floor $e_{i,T}\ge e_i^*$ at horizon end, and each accepted flexibility order $o\in\mathcal{O}_t^{\rm rem}$ requires nonpositive battery power throughout its delivery window $[a_o,b_o)$ with cumulative delivered energy $-\Delta\sum_{\tau=a_o}^{b_o-1}p_{i,\tau}\ge q_o$.

Buildings couple through shared feeder import and ramping inequalities of the linear form $\sum_{i=1}^N H g_i \le b$ on net building imports $g_{i,\tau}=d_{i,\tau}+p_{i,\tau}$. Under bounded exogenous load uncertainty $d_i\in[\hat d_i-\epsilon_i,\hat d_i+\epsilon_i]$ and assigned per-building row budgets $\beta_i$ satisfying $\sum_{i=1}^N \beta_i\le b$, each building enforces the robust local row constraint
\begin{equation}
H_r p_i + H_r\hat d_i + |H_r|\epsilon_i \le \beta_{i,r}.
\label{eq:robustrow}
\end{equation}
At online decision step $t$, executed prefix actions irreversibly fix the realized billing peak $P_{t-1}=\max_{0\le\tau<t}\sum_{i=1}^N\pos{g_{i,\tau}}$ (with $P_{-1}=0$) and induce the \emph{prefix-conditioned residual state}
\begin{equation}
z_t=\bigl(t,\,e_t,\,p_{t-1},\,P_{t-1},\,\mathcal{O}_t^{\rm rem},\,\beta_t^{\rm rem},\,\theta_t,\,\info_t\bigr),
\label{eq:state}
\end{equation}
which bundles live hardware parameters $\theta_t$ and causal information $\info_t$ (import tariffs $\pi_\tau\ge 0$, realized prefix loads, causal demand forecasts, and arriving service requests). Over any remaining suffix schedule $p=\{p_{i,\tau}\}_{\tau=t}^{T-1}$, residual operating cost sums net import/export energy charges, battery throughput wear, quadratic slew-rate smoothing, and incremental peak-demand ratchets above $P_{t-1}$:
\begin{align}
\cost_t(p;d,z_t) &= \sum_{\tau=t}^{T-1}\sum_{i=1}^N\Bigl[\Delta\pi_\tau\bigl(\pos{g_{i,\tau}}-0.4\pos{-g_{i,\tau}}\bigr)
+0.02\Delta|p_{i,\tau}|+0.005(p_{i,\tau}-p_{i,\tau-1})^2\Bigr]\nonumber\\
&\quad+0.15\Bigl[\max_{t\le\tau<T}\sum_{i=1}^N\pos{g_{i,\tau}}-P_{t-1}\Bigr]_+.
\label{eq:cost}
\end{align}
Point-forecast continuation cost $\widehat\cost_t$ evaluates \eqref{eq:cost} at nominal forecast $\hat d$, whereas worst-corner continuation cost $\overline\cost_t$ evaluates \eqref{eq:cost} at upper demand envelope $\bar d=\hat d+\epsilon$. Reliably delivered flexibility orders pay $V\in\{2,5,10\}\text{ USD}$; closed-loop net return equals reliable service value minus realized operating cost.

\section{Fixed-Sign Action Simplices and Continuation-Cost Contracts}
\label{sec:interfaces}
\label{sec:contracts}

\subsection{Cross-Zero Concavity and Nested Fixed-Sign Simplices}

Because $\eta_i^{-1}\ge\eta_i$ whenever $\eta_i\in(0,1]$, the energy flux map $\phi_i(p)$ in \eqref{eq:energy} is piecewise-linear \emph{concave} with a slope discontinuity at $p=0$. As Pitfall~1 demonstrated ($e_3(m)=1.0749 > E_i^{\max}=1$; complete derivation in Appendix~\ref{app:proofs}), convex interpolation across trajectories with opposing power signs can breach upper capacity limits even when both endpoints are strictly safe and share a negative initial action. Conditioning on a single sign assignment $s\in\{-1,+1\}^{T-t}$ over the remaining suffix renders \eqref{eq:energy} exact and affine, defining a convex residual polytope $\poly_s(z_t)$ (incorporating both rational efficiency endpoints whenever $\eta_i\in[\underline{\eta}_i,\overline{\eta}_i]$ is interval-certified):

\begin{proposition}[Fixed-Sign Hull and Suffix Soundness]
\label{prop:hull}
Suppose vertices $v^{(0)},\dots,v^{(K-1)}\in\poly_s(z_t)$ share the executed prefix and residual task specification in $z_t$. Then every convex combination $p=\sum_{k=0}^{K-1} w_k v^{(k)}$ ($w_k\ge 0$, $\sum_{k=0}^{K-1}w_k=1$) satisfies all power, capacity, service-window, terminal-recovery, and robust shared-row constraints; moreover, executing first-step action $p_t$ under any realized demand $d_t\in[\hat d_t-\epsilon_t,\hat d_t+\epsilon_t]$ leaves the truncated suffix $p_{t+1:T-1}$ feasible for $z_{t+1}$.
\end{proposition}

\begin{proof}[Proof Sketch]
On sign cell $s$, energy evolution \eqref{eq:energy} and all physical, service, recovery, and robust row inequalities \eqref{eq:robustrow} are affine. Observing an in-support $d_t$ eliminates step-$t$ uncertainty ($|H_{r,t}|(d_t-\hat d_t)\le |H_{r,t}|\epsilon_t$) and updates $z_{t+1}$ consistently. Complete proof appears in Appendix~\ref{app:proofs}.
\end{proof}

Starting from a two-vertex backup segment $\tube_2\subseteq\poly_s(z_t)$, we append vertices via closed-form directional ray clipping $\lambda_{\max}=\min_{r:A_rd>0}(b_r-A_rp)/(A_rd)$ along low-price charging recovery, high-price discharge substitution, and community peak-shaving directions. This constructs a nested simplex hierarchy $\tube_2\subseteq\tube_4\subseteq\tube_6\subseteq\tube_8\subseteq\poly_s(z_t)$ in which a neural policy maps observations directly to softmax weights $w\in\Delta^{K-1}$ in $O(KT)$ arithmetic with zero inner solver iterations.

\begin{theorem}[Three Restricted-Domain Suboptimality Losses]
\label{thm:decomp}
For any residual state $z_t$, cost functional $J$, full feasible domain $\mathcal{F}$, fixed-sign polytope $\poly_s\subseteq\mathcal{F}$, action simplex $\tube\subseteq\poly_s$, and policy trajectory $p_\pi\in\tube$, suboptimality decomposes into three nonnegative terms:
\begin{equation}
J(p_\pi)-J_{\mathcal{F}}^*
=\underbrace{J_{\poly_s}^*-J_{\mathcal{F}}^*}_{\Delta_{\rm mode}}
+\underbrace{J_{\tube}^*-J_{\poly_s}^*}_{\Delta_{\rm geom}}
+\underbrace{J(p_\pi)-J_{\tube}^*}_{\Delta_{\rm opt}},
\label{eq:loss}
\end{equation}
where $J_D^* = \inf_{p\in D} J(p)$ and $J_{\tube_K}^*$ is monotonically nonincreasing in vertex count $K$.
\end{theorem}

\subsection{Witnessed ($\exists$) and Universal ($\forall$) Continuation-Cost Contracts}

Certifying runtime economic performance under load uncertainty relies on exact demand monotonicity of the residual objective \eqref{eq:cost}:

\begin{lemma}[Worst-Corner Rectangular Demand Envelope]
\label{lem:envelope}
For any fixed suffix schedule $p$ and nonnegative import tariffs $\pi_\tau\ge 0$, worst-case continuation cost over rectangular demand support is attained at the upper corner $\bar d=\hat d+\epsilon$:
\begin{equation}
\sup_{d\in[\hat d-\epsilon,\hat d+\epsilon]}\cost_t(p;d,z_t)=\cost_t(p;\hat d+\epsilon,z_t).
\end{equation}
\end{lemma}

Lemma~\ref{lem:envelope} enables two complementary runtime cost contracts:
\begin{enumerate}
    \item \textbf{Existential ($\exists$) witnessed Bellman filter:} Let $c_t(z_t,a_t,d_t)$ denote the realized stage cost at step $t$ (incorporating incremental peak charge $0.15(P_t-P_{t-1})$) and let $U_t(z_t)$ denote the worst-corner continuation bound associated with a certified reference witness $p^{\rm ref}$. A proposed local action $a_t$ passes the runtime filter if and only if it admits a certified suffix satisfying
    \begin{equation}
    c_t(z_t,a_t,d_t)+U_{t+1}(z_{t+1})\le U_t(z_t)+\varepsilon_t;
    \label{eq:bellman}
    \end{equation}
    otherwise $p_t^{\rm ref}$ executes. Whenever a mid-horizon shock or escrow update $u\in\mathcal{U}$ installs a revised contract, its jump is bounded by $U_u^{\rm new}(z_u)-U_u^{\rm old}(z_u)\le \delta_u$.
    \item \textbf{Universal ($\forall$) secant-majorant local polytope:} To grant communication- and solver-free local freedom across an entire polytopic neighborhood, we upper-bound each convex tariff and quadratic slew term on local coordinate bounds $[a,b]$ by its linear upper secant $S_f(x)=f(a)+\frac{f(b)-f(a)}{b-a}(x-a)\ge f(x)$ (never tangent linearizations, which under-bound convex costs). Imposing the resulting affine cost majorant $M_i(p_i)\le u_i$ alongside a local peak cap $\bar d_{i,\tau}+p_{i,\tau}\le h_i$ defines the cost-certified local polytope $\mathcal{A}_i(u_i)=\{p_i\in\poly_{s_i}(z_t): M_i(p_i)\le u_i,\;\bar d_{i,\tau}+p_{i,\tau}\le h_i\}$.
\end{enumerate}

\begin{theorem}[Telescoping Finite-Horizon Certified Cost Bound]
\label{thm:budget}
If Bellman acceptance \eqref{eq:bellman} holds at every transition $t\in\{0,\dots,T-1\}$, contract updates satisfy $U_u^{\rm new}\le U_u^{\rm old}+\delta_u$, all residual obligations clear by $T$, and $U_T=0$, then cumulative realized operating cost satisfies
\begin{equation}
\sum_{t=0}^{T-1}c_t(z_t,a_t,d_t) \le U_0(z_0) + \sum_{t=0}^{T-1} \varepsilon_t + \sum_{u\in\mathcal{U}}\delta_u.
\end{equation}
\end{theorem}

\begin{proposition}[Composable Universal Product Contract]
\label{prop:product}
If every unit $i\in\{1,\dots,N\}$ selects any trajectory inside $\mathcal{A}_i(u_i)$ with $\sum_{i=1}^N \beta_i\le b$, then every joint product schedule $p\in\prod_{i=1}^N\mathcal{A}_i(u_i)$ satisfies all local and shared physical constraints and guarantees
\begin{equation}
\cost_t(p;d,z_t)\le U^{\rm prod}\triangleq \sum_{i=1}^N u_i + 0.15\pos{\sum_{i=1}^N h_i - P_{t-1}}, \qquad \forall d\in[\hat d-\epsilon,\hat d+\epsilon].
\end{equation}
\end{proposition}

\begin{theorem}[Concave Width--Budget Scaling]
\label{thm:width}
For any fixed compact convex polytope $\poly$ and continuous convex cost $F$, coordinate action width $W_j(u)=\max_{p\in\mathcal{A}(u)}p_j-\min_{p\in\mathcal{A}(u)}p_j$ over $\mathcal{A}(u)=\{p\in\poly: F(p)\le u\}$ is nondecreasing and concave on $\{u: \mathcal{A}(u)\neq\emptyset\}$.
\end{theorem}

\section{Escrowed Quota Coordination and Time-Resolved Admission}
\label{sec:coord}

\subsection{Shrink-Before-Expand Peak-Consistent Escrow}
When buildings reallocate shared-row budgets from $\beta^{\rm old}$ to $\beta^{\rm new}$, uncoordinated updates risk transient violations of $\sum_i\beta_i\le b$. Coordinators therefore enforce a two-phase \emph{shrink-before-expand} escrow protocol via componentwise intersection $\Gamma_i=\min(\beta_i^{\rm old},\beta_i^{\rm new})$: Phase~1 installs only quota contractions together with certified local witnesses, and Phase~2 expands recipient quotas to $\beta^{\rm new}$ strictly after barrier acknowledgment of all contractions ($O(m(R+T))$ incremental cache updates for $m$ participating units over $R$ rows and $T$ steps). To eliminate peak-ratchet collisions across step sizes $\{0.15,0.30,0.50\}\text{ kW}$, candidate multirow transfers update a merged community import ledger
\begin{equation}
G_\tau^{\rm new}=G_\tau^{\rm old}+\sum_{i\in S}\Bigl(\pos{\hat d_{i,\tau}+p_{i,\tau}^{\rm new}}-\pos{\hat d_{i,\tau}+p_{i,\tau}^{\rm old}}\Bigr),
\label{eq:merged}
\end{equation}
accepting a transfer only when combined energy plus incremental community peak cost strictly improves.

\subsection{Solver-Free Time-Resolved Service Admission}
When an online service request $(q,V)$ arrives at clock $t$, a capped water-filling allocator partitions delivery volume $q_i=\min(\bar q_i,\nu w_i)$ and shifts post-window recovery quotas against \eqref{eq:robustrow} in closed form, requiring zero online MILP calls. Let $z^a$ and $z^r$ denote the candidate post-decision residual states under acceptance and rejection, $\widehat C^0(\cdot)$ their committed continuation baselines, and $W_\phi(z)\approx\E[R_{\rm future}-(C_{\rm future}-C^0(z))\mid z]$ a learned future residual opportunity value trained on disjoint rollouts. Because $\widehat C^0$ internalizes existing commitments exactly once, the non-double-counting admission gate accepts $(q,V)$ if and only if
\begin{equation}
V-\bigl(\widehat C^0(z^a)-\widehat C^0(z^r)\bigr)+W_\phi(z^a)-W_\phi(z^r) > 0.
\label{eq:admission}
\end{equation}
Preserving the time-indexed remaining charging vector inside $z_t$ rather than collapsing to scalar capacity summaries is structurally indispensable:

\begin{proposition}[Scalar-Summary Admission Regret Floor]
\label{prop:compression}
There exist pairs of residual states sharing identical decision clock, battery state of charge, active obligations, aggregate remaining charging quota, tariff vector, and arriving order---with acceptance physically feasible in both---whose optimal admission decisions are opposite. Consequently, any randomized admission rule depending only on those scalar totals suffers strictly positive worst-case regret, and incurs at least $1414511/2187000\approx\$0.647$ uniform-prior regret across a $100$-state, $8$-slot benchmark where a time-resolved witness attains $0$ regret and $100\%$ decision accuracy.
\end{proposition}

\section{Empirical Evaluation}
\label{sec:eval}

We evaluate all mechanisms across $N\in\{4,8,17\}$ residential building cohorts ($T=24\text{ h}$) spanning $70$ non-overlapping test days, four feeder capacity loadings ($\{0.25,0.50,0.75,0.90\}$), $10$ independent training seeds, and an independently frozen $120$-scenario confirmation cohort pairing unseen building groupings with perturbed hardware ($\{4.8\text{--}8.0\}\text{ kWh}$, $\{3.8\text{--}6.2\}\text{ kW}$, $\rho\in\{0.86\text{--}0.94\}$). Uncertainty quantification uses $10{,}000$ three-day moving-block bootstraps ($95\%$ CI) and exact ten-seed Wilcoxon signed-rank tests with Holm multiplicity correction. Every accepted trajectory across all $1.26\times 10^6$ closed-loop evaluation rows passes an independent exact rational (\texttt{fractions.Fraction}) physical audit with $0$ battery, deadline, or shared-row violations.

\subsection{Geometry Scaling, Constrained Navigation, and Cost-Envelope Phase Transitions}
\label{sec:eval_geom}

Across $4{,}480$ state-path configurations (Figure~\ref{fig:geom}a), upgrading from a 1D backup segment to the nested $6$-vertex fixed-sign simplex increases path-mean action width by $+87.14\%$ ($0.447\to 0.837\text{ kW}$); adding two further rays ($K=8$) yields identical mean width ($0.837\text{ kW}$), while the unpartitioned fixed-mode LP upper bound reaches $2.920\text{ kW}$. Applying Theorem~\ref{thm:decomp} on common states across $168$ scenarios attributes $0.337\text{ USD/day}$ ($95\%$ CI $[0.295,0.384]$) to simplex geometry and $0.086\text{ USD/day}$ to policy optimization ($0.000\text{ USD/day}$ nominal mode loss, whereas exhaustive sign enumeration on $80$ tightly coupled $N=2,T=6$ windows reveals a $0.591\text{ USD/day}$ joint sign-selection gap). At the same time, preterminal worst-step width reaches $0.2\text{ kW}$ in $0/4{,}480$ runs ($16/4{,}480$ even under the full mode LP), because pinched preterminal states are physically constrained by upper/lower energy limits ($39.7\%+20.8\%$ of active blocking rows) and delivery windows ($20.5\%$) rather than ray count.

\begin{labfigure}[!htb]{Action geometry, policy navigation, and universal cost-envelope transitions. \textbf{(a)}~Path-mean action width across $4{,}480$ state-path runs expands by $+87.1\%$ ($0.447\to 0.837\text{ kW}$ from 1D segment to $6$-vertex simplex), alongside the $0/4{,}480$ preterminal worst-step physical boundary. \textbf{(b)}~$2\times 2$ factorial excess operating cost versus full-horizon MILP ($16{,}800$ runs/row; $-0.983\text{ USD/day}$ geometry main effect, $78.6\%$ interior-point QP stall rate). \textbf{(c)}~Universal secant-majorant cost-envelope scan ($588$ cases) exhibiting a sharp transition to $100\%$ certification and $100\%$ chord retention at relative budget slack $\delta=20\%$.}{fig:geom}
\labincludegraphics[0.98\linewidth]{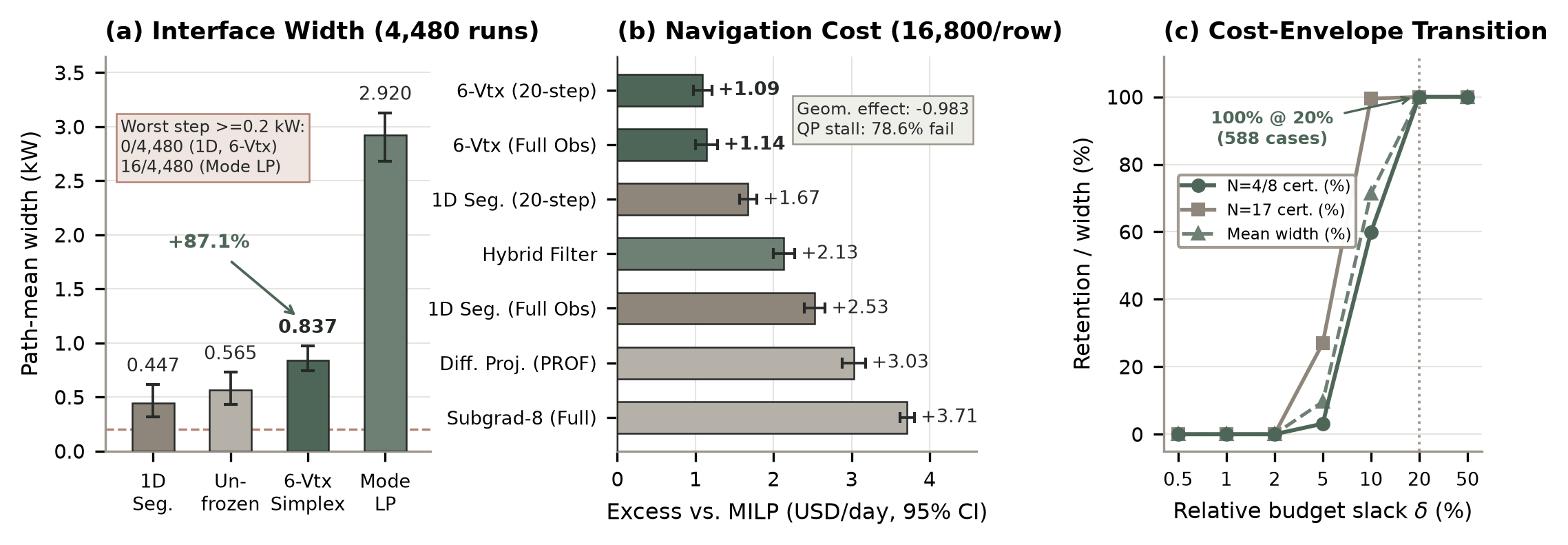}
\end{labfigure}

\begin{labtable}[!htb]{Six-group constrained policy navigation versus full-horizon MILP ($\$27.19$/day oracle, $16{,}800$ closed-loop runs per row; cost and excess in USD/day) and confirmation latency/CPU benchmarks.}{tab:nav}{Lrrrrr}
\labh{Observation / Action Interface} & \labh{Cost} & \labh{Excess} & \labh{95\% CI} & \labh{P95 Ratio} & \labh{CPU (s)} \\\labheadrule
20-step Obs / 1D Backup Segment & $28.87$ & $+1.67$ & $[1.57,\, 1.79]$ & $0.216$ & $2.06$ \\\labrowrule
Full-Horizon Obs / 1D Backup Segment & $29.72$ & $+2.53$ & $[2.40,\, 2.66]$ & $0.232$ & $2.14$ \\\labrowrule
\textbf{20-step Obs / 6-Vertex Simplex} & $\mathbf{28.28}$ & $\mathbf{+1.09}$ & $[0.98,\, 1.21]$ & $\mathbf{0.222}$ & $\mathbf{1.99}$ \\\labrowrule
Full-Horizon Obs / 6-Vertex Simplex & $28.34$ & $+1.14$ & $[1.01,\, 1.28]$ & $0.229$ & $2.09$ \\\labrowrule
Full-Horizon / Hybrid Safety Filter & $29.33$ & $+2.13$ & $[2.00,\, 2.27]$ & $0.234$ & $2.68$ \\\labrowrule
Full-Horizon / Diff.\ Projection (PROF) & $30.22$ & $+3.03$ & $[2.88,\, 3.18]$ & $0.226$ & $2.10$ \\\labrowrule
Full-Horizon / Subgradient-8 & $30.90$ & $+3.71$ & $[3.62,\, 3.81]$ & $0.238$ & $2.68$ \\\labrowrule
Interior-Point Simplex QP (6-Vertex) & \textemdash & \textemdash & $3{,}602/16{,}800$ & ($78.6\%$ stall) & $1.70$ \\
\end{labtable}

Table~\ref{tab:nav} and Figure~\ref{fig:geom}b confirm Pitfall~1 at scale. Inside the narrow 1D backup segment, providing full-day forecasts \emph{degrades} realized cost by $+\$0.851$/day ($28.87\to 29.72\text{ USD}$). Expanding to the $6$-vertex fixed-sign simplex eliminates this pathology ($-0.983\text{ USD/day}$ factorial geometry main effect, CI $[-1.053,-0.908]$; $-0.798\text{ USD/day}$ observation--geometry interaction, both $p=0.002$). Consequently, the $20$-step $6$-vertex policy clears a $5\%$ noninferiority margin relative to full-horizon MILP ($+\$0.270$, CI $[+0.004,+0.513]$) at $0.222\times$ ($4.5\times$ faster) P95 first-step latency, outperforming frozen safety baselines ($-\$0.41$ to $-\$1.19$/day), differentiable Euclidean projection \textsc{PROF} ($+\$3.03$/day), and subgradient-8 ($+\$3.71$/day). Meanwhile, solving a stabilized interior-point QP over the simplex stalls on $78.56\%$ of runs under online step budgets ($83.7\%$ at $N=8$, $96.25\%$ at $N=17$; extended cohorts in Appendix~\ref{app:extended}). In the $588$-case universal cost-envelope scan (Figure~\ref{fig:geom}c), secant-majorant polytopes are empty at $\delta\le 2\%$, reach $73.6\%$ ($433/588$) at $\delta=10\%$, and achieve \textbf{$100\%$ certification ($588/588$) with $1.000$ mean chord retention at $\delta=20\%$}.

\subsection{Peak-Consistent Escrowed Swaps and Post-Shock Reconfiguration}
\label{sec:eval_escrow}

Over $33{,}600$ main counterfactual transfer opportunities (Figure~\ref{fig:escrow}a), peak-blind quota swaps commit $8{,}686$ times and lose $-\$5.86$ net because $-\$3.75$ of unpriced community peak ratchets wipe out local energy gains. Gating a single merged row reduces commits to $489$ ($-\$0.05$ net). Pairing multirow shrink-before-expand escrow with the community peak ledger \eqref{eq:merged} commits $23{,}789$ transfers ($56.4\%$ net positive), generating \textbf{$+\$1{,}269.21$ nominal net savings} ($+\$592.80$ peak-charge reduction) and \textbf{$+\$3{,}722.56$ across $60{,}968$ asymmetric $\pm 0.8\text{ kW}$ load-shock pairs} (compared with $+\$1{,}444.53$ under peak-blind swaps, which incur $-\$404.60$ in peak penalties).

\begin{labfigure}[!htb]{Peak-consistent escrowed coordination and post-shock reconfiguration. \textbf{(a)}~Shrink-before-expand escrow with community peak accounting flips $-\$5.86$ blind-swap losses into $+\$1{,}269.21$ nominal savings ($+\$593$ peak saving) and $+\$3{,}722.56$ shock savings. \textbf{(b)}~Across $1{,}080$ confirmation hardware shocks ($P_i\leftarrow 0.8P_i$, $\rho\leftarrow 0.85$), flexibility domains frozen at $t_0$ collapse to $0.6\%\text{--}66.7\%$ availability, whereas online residual contracts retain $94.5\%$ availability within $+\$0.111$/day of central residual MILP. \textbf{(c)}~Paired operating-cost reduction of performance-bounded over safety-only recertification across all loading strata and confirmation ($0/8{,}640$ shared-row violations, $p<2\times 10^{-5}$).}{fig:escrow}
\labincludegraphics[0.98\linewidth]{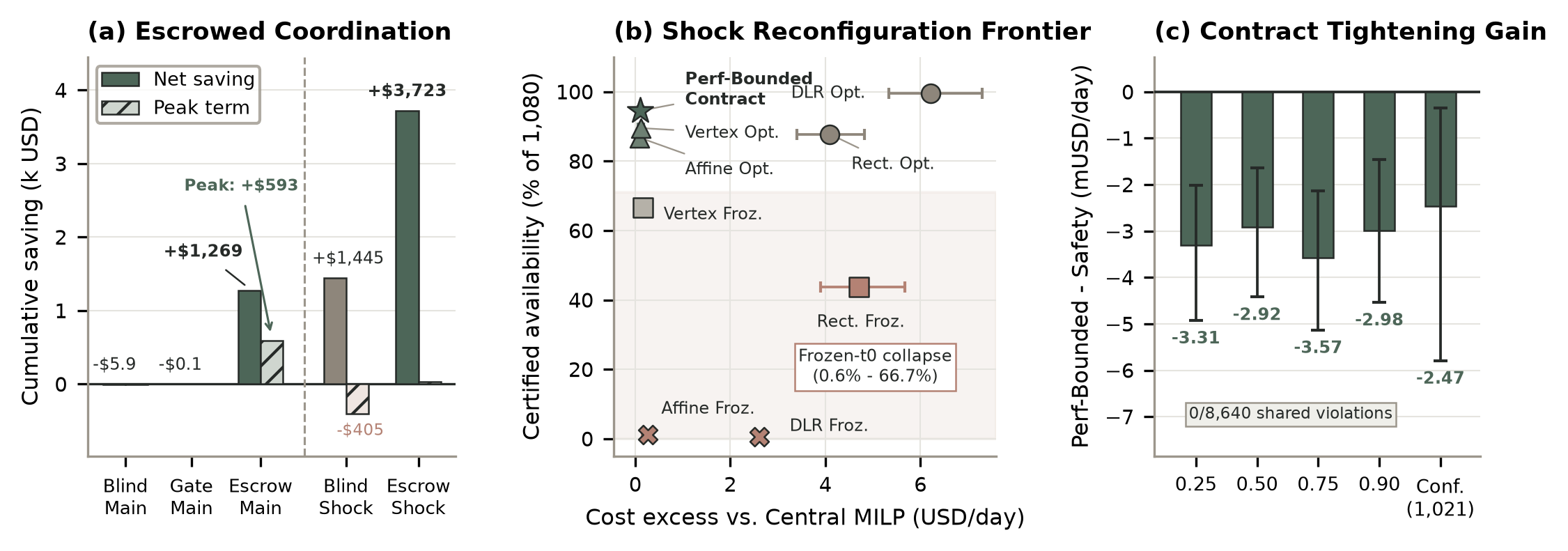}
\end{labfigure}

\begin{labtable}[!htb]{Post-shock reconfiguration across $1{,}080$ confirmation fault events ($P_i\leftarrow 0.8P_i$, $\rho\leftarrow 0.85$) relative to Central Residual MILP ($\$21.91$/day, $1{,}080/1{,}080$ feasible; excess and CI in USD/day). $^\ast$Single paired date ($n=6$).}{tab:shock}{Lrrrrr}
\labh{Flexibility / Reconfiguration Method} & \labh{Certified Avail.} & \labh{Excess} & \labh{95\% CI} & \labh{P95 (s)} & \labh{CPU (s)} \\\labheadrule
Heterogeneous DLR Frozen-$t_0$ & $0.6\%$ ($6/1{,}080$) & $+2.61^\ast$ & $[2.61,\, 2.61]$ & $0.00$ & $2.09$ \\\labrowrule
Causal-Affine Box Frozen-$t_0$ & $1.2\%$ ($13/1{,}080$) & $+0.26$ & $[0.15,\, 0.26]$ & $0.00$ & $6.59$ \\\labrowrule
Rectangular Box Frozen-$t_0$ & $43.8\%$ ($473/1{,}080$) & $+4.71$ & $[3.90,\, 5.67]$ & $0.00$ & $3.68$ \\\labrowrule
Vertex Hull Frozen-$t_0$ & $66.7\%$ ($720/1{,}080$) & $+0.16$ & $[0.10,\, 0.23]$ & $0.00$ & $6.95$ \\\labrowrule
Heterogeneous DLR Residual Opt. & $\mathbf{99.6\%}$ ($1{,}076/1{,}080$) & $+6.21$ & $[5.34,\, 7.29]$ & $30.03$ & $31.00$ \\\labrowrule
Rectangular Residual Price Opt. & $87.8\%$ ($948/1{,}080$) & $+4.10$ & $[3.40,\, 4.82]$ & $3.21$ & $3.10$ \\\labrowrule
Causal-Affine Residual Price Opt. & $86.8\%$ ($937/1{,}080$) & $+0.10$ & $[0.07,\, 0.11]$ & $10.69$ & $7.23$ \\\labrowrule
Vertex Hull Residual Price Opt. & $89.5\%$ ($967/1{,}080$) & $+0.11$ & $[0.05,\, 0.17]$ & $8.19$ & $6.89$ \\\labrowrule
Safety-Only Residual Contract & $94.5\%$ ($1{,}021/1{,}080$) & $+0.113$ & $[0.057,\, 0.168]$ & $\mathbf{1.83}$ & $2.28$ \\\labrowrule
\textbf{Performance-Bounded Contract} & $\mathbf{94.5\%}$ ($1{,}021/1{,}080$) & $\mathbf{+0.111}$ & $[0.056,\, 0.166]$ & $3.16$ & $2.78$ \\
\end{labtable}

When unanticipated capability deratings ($P_i\leftarrow 0.8P_i$, $\rho\leftarrow 0.85$) occur mid-day (Table~\ref{tab:shock}, Figure~\ref{fig:escrow}b--c), flexibility sets frozen at $t_0$ collapse: dynamic recovery curves retain $0.6\%$ availability, causal-affine boxes $1.2\%$, rectangular boxes $43.8\%$, and vertex hulls $66.7\%$. Online residual re-certification restores availability to \textbf{$94.5\%$ ($1{,}021/1{,}080$)} at $3.16\text{ s}$ P95 latency ($2.78\text{ s}$ mean CPU), matching Central Residual MILP within \textbf{$+\$0.111$/day} ($[0.056,0.166]$) and strictly improving over safety-only recertification across all $7{,}560$ main and $1{,}080$ confirmation shocks ($-2.47$ to $-3.57\text{ mUSD/day}$, all $95\%$ CIs $<0$, $0/8{,}640$ shared violations).

\subsection{Online Service Admission and Unified Resource Footprint}
\label{sec:eval_admit}

Figure~\ref{fig:admit} and Table~\ref{tab:admit} separate fast admission gating from ongoing trajectory re-dispatch. Across all five arrival and scarcity regimes, zero-solver water-filling paired with our non-double-counting score \eqref{eq:admission} captures $\$3.20\text{--}\$11.80$/day ($87\%\text{--}101\%$ of online MILP's reliable service value versus $\$0.00$/day for a reserve-obligation tube) in $3.65\text{ s}$ CPU ($22.0\times$ confirmation speedup versus $80.38\text{ s}$; $28.7\times$ main speedup, $2.47\text{ s}$ versus $70.80\text{ s}$). Its net return nevertheless trails myopic online MILP by $\$13.81$/day ($-\$23.12$ versus $-\$9.30$/day, Holm $p=0.061$ balanced / $p=0.016$ pooled). Crucially, replacing the neural opportunity score with an \emph{exact-MILP} admission gate inside the same non-reoptimizing water-filling allocator leaves operating cost virtually unchanged ($\$34.12$ versus $\$34.91$/day at $21.44\text{ s}$ CPU), whereas Periodic MILP ($2$ re-solves/day, $21.66\text{ s}$) cuts the deficit in half ($-\$16.71$/day). Thus \textbf{missing mid-horizon trajectory re-optimization---not admission gate inaccuracy---accounts for the remaining cost gap}. Across the cross-task resource ledger (Figure~\ref{fig:admit}c), uncached row-matrix serialization in admission reaches $1{,}038\text{ Mbit}$ versus $6.8\text{ Mbit}$ in control and $2.3\text{ Mbit}$ in shock recertification.

\begin{labfigure}[!htb]{Online service admission and cross-task resource footprint. \textbf{(a)}~Net return versus full-horizon CPU across $1{,}200$ confirmation runs per method, isolating zero-solver water-filling from exact-MILP gating and periodic re-optimization. \textbf{(b)}~Reliable service value across five arrival and recovery-scarcity regimes ($87\%\text{--}101\%$ of online MILP at zero online solver calls versus $\$0.00$ reserve-obligation tube). \textbf{(c)}~Operation CPU versus logical message payload across all four closed-loop tasks.}{fig:admit}
\labincludegraphics[0.98\linewidth]{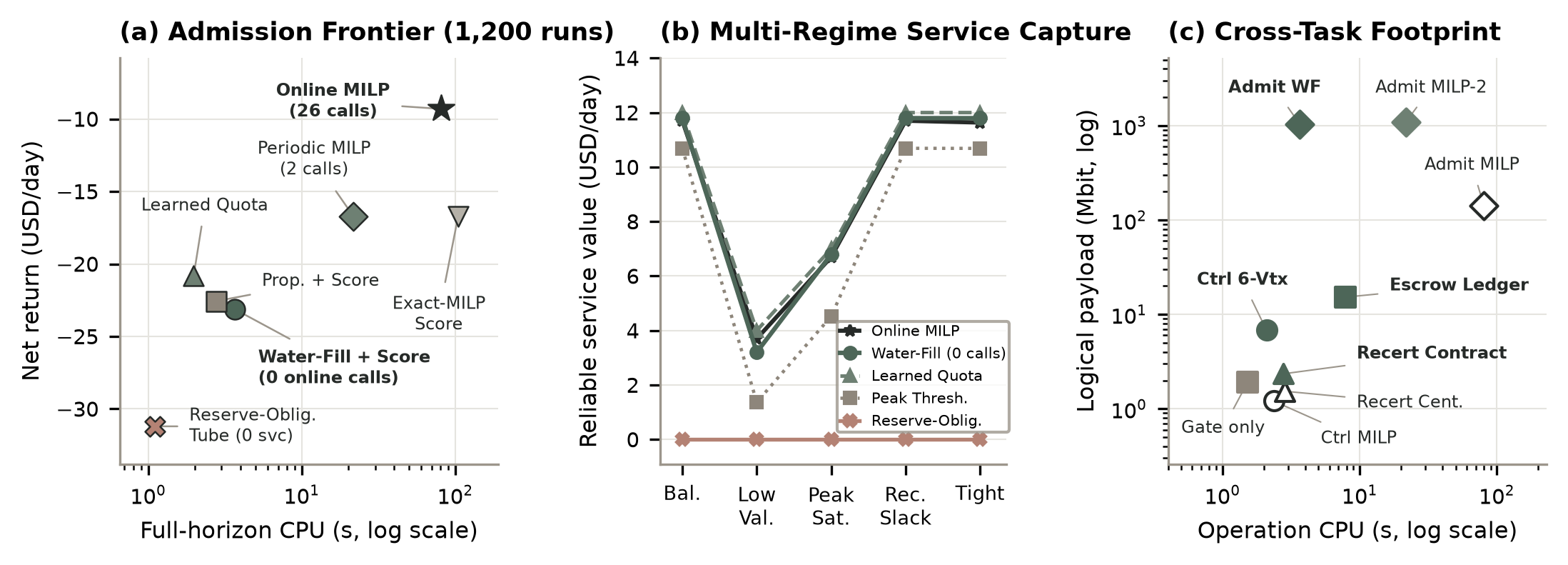}
\end{labfigure}

\begin{labtable}[!htb]{Online service admission confirmation benchmark ($1{,}200$ runs/method, Balanced regime; operating cost, reliable service value, and net return in USD/day; online MILP calls and full-horizon CPU).}{tab:admit}{Lrrrrr}
\labh{Allocator / Admission Gate} & \labh{Cost} & \labh{Service} & \labh{Net Return} & \labh{Calls} & \labh{CPU (s)} \\\labheadrule
Reserve-Obligation Tube & $31.20$ & $0.00$ & $-31.20$ & $6.7$ & $\mathbf{1.10}$ \\\labrowrule
\textbf{Capped Water-Fill + Opportunity Score} & $34.91$ & $11.80$ & $-23.12$ & $\mathbf{0.0}$ & $3.65$ \\\labrowrule
Capped Water-Fill + Exact-MILP Gate & $34.12$ & $11.78$ & $-22.34$ & $8.4$ & $21.44$ \\\labrowrule
Proportional Split + Opportunity Score & $34.54$ & $11.98$ & $-22.56$ & $3.7$ & $2.78$ \\\labrowrule
Learned Quota Split (Zero Re-Opt) & $32.81$ & $\mathbf{12.00}$ & $-20.81$ & $3.7$ & $1.98$ \\\labrowrule
Periodic MILP Re-Dispatch ($2$ Calls) & $28.71$ & $\mathbf{12.00}$ & $-16.71$ & $2.0$ & $21.66$ \\\labrowrule
\textbf{Myopic Online MILP (Full Re-Opt)} & $\mathbf{21.00}$ & $11.70$ & $\mathbf{-9.30}$ & $26.0$ & $80.38$ \\
\end{labtable}

\section{Limitations and Operational Boundaries}
\label{sec:limitations}

Our empirical and theoretical audits delineate four explicit operational boundaries:
\begin{enumerate}
    \item \textbf{Pinched preterminal states ($0/4{,}480$ worst-step width $\ge 0.2\text{ kW}$):} While $6$-vertex simplices expand path-mean action width by $+87.14\%$, preterminal steps where upper/lower capacity limits ($60.5\%$) and service deadlines ($20.5\%$) bind simultaneously leave negligible slack even under the full fixed-mode LP ($16/4{,}480$), requiring discrete mode-switching bridges in small tightly coupled cohorts ($0.591\text{ USD/day}$ mode gap at $N=2,T=6$).
    \item \textbf{Iterative QP stalls under finite step budgets ($78.56\%$ incomplete):} Stabilized interior-point simplex QPs hit iteration or accuracy caps on $83.7\%$ ($N=8$) to $96.25\%$ ($N=17$) of runs, motivating direct $O(KT)$ vertex softmax parameterizations for sub-second control loops.
    \item \textbf{Ongoing trajectory re-optimization versus fast admission:} Solver-free admission matches online-MILP service capture ($87\%\text{--}101\%$) at $22\times\text{--}29\times$ lower CPU, but closing the remaining $\$13.81$/day dispatch cost gap requires pairing fast admission with lightweight periodic trajectory re-solvers ($2$ MILP calls halve the gap).
    \item \textbf{Logical state payloads and calendar generalization:} Full residual row serialization in uncached online admission reaches $1{,}038\text{ Mbit}$ (versus $2.3\text{--}15.2\text{ Mbit}$ in recertification, control, and escrow), motivating incremental row-delta caching; moreover, confirmation cohorts evaluate unseen building groupings and hardware parameters on test calendar dates, leaving multi-year out-of-calendar weather testing to future work.
\end{enumerate}

\section{Discussion and Conclusion}
\label{sec:conclusion}

Across $1.26\times 10^6$ closed-loop runs verified in exact rational arithmetic, our study establishes a foundational principle for safe learning-enabled autonomy: \emph{whenever cyber-physical agents carry persistent commitments across a horizon, physical viability cannot be certified separately from action-space geometry and continuation cost.} Viability-only shields invite four silent closed-loop failures---cross-sign convex combinations breach battery capacity via asymmetric conversion kinks, narrow 1D backup segments bottleneck expressive policies until fuller forecasts degrade realized cost, locally feasible quota trades trigger community peak penalties, and static midnight flexibility tubes collapse under mid-day hardware faults. Elevating the prefix-conditioned residual state $z_t$ transforms runtime assurance from a myopic geometric override into a composable, performance-bounded autonomy contract.

For engineers deploying cooperative storage and autonomous energy fleets, our findings yield four actionable design rules:
\begin{enumerate}
    \item \textbf{Parameterize fixed-sign six-vertex simplices rather than inner QP layers:} Closed-form directional simplices expand mean width by $+87.1\%$, reverse the forecast curse ($-\$0.983$/day), and run at $0.222\times$ P95 first-step latency without the $78.6\%$ stall rate of embedded simplex QPs.
    \item \textbf{Re-certify residual cost contracts online after hardware shocks:} Live residual contracts sustain $94.5\%$ post-fault availability within $+\$0.111$/day of central MILP in $2.78\text{ s}$ CPU (versus $0.6\%\text{--}66.7\%$ frozen collapse), pairing witnessed Bellman filters with $20\%$-slack secant-majorant polytopes ($100\%$ chord retention) when solver-free local execution is required.
    \item \textbf{Gate decentralized quota swaps on shrink-before-expand peak ledgers:} Enforcing two-phase intersection barriers alongside merged community peak accounting turns $-\$5.86$ blind-swap losses into $+\$1{,}269$ nominal and $+\$3{,}723$ shock net savings with zero feeder breaches.
    \item \textbf{Pair solver-free time-resolved admission with periodic re-dispatch and row caching:} Retaining time-indexed charging vectors captures $87\%\text{--}101\%$ of service revenue at $22\times\text{--}29\times$ lower CPU while avoiding the $\ge\$0.647$ scalar-summary regret floor, and adding two periodic MILP re-solves halves the non-reoptimizing dispatch gap.
\end{enumerate}

More broadly, performance-bounded residual safety contracts offer an auditable blueprint for multi-agent fleets governed by irreversible resource budgets, service-level deadlines, and shared infrastructure limits---spanning EV charging depots, microgrids, and deadline-constrained robotic teams. Extending secant-majorant cost contracts and two-phase escrow invariants to nonlinear AC power-flow manifolds and hardware-in-the-loop degradation dynamics provides a direct path toward fast, provably safe, and economically reliable autonomous infrastructure.

\begin{ack}
\labstandardack
\end{ack}

\bibliography{refs}

\begin{thebibliography}{29}
\providecommand{\natexlab}[1]{#1}
\providecommand{\url}[1]{\texttt{#1}}
\expandafter\ifx\csname urlstyle\endcsname\relax
  \providecommand{\doi}[1]{doi: #1}\else
  \providecommand{\doi}{doi: \begingroup \urlstyle{rm}\Url}\fi

\bibitem[Adelman(2007)]{E4L07}
Daniel Adelman.
\newblock Dynamic bid prices in revenue management.
\newblock \emph{Operations Research}, 55\penalty0 (4):\penalty0 647--661, 2007.
\newblock \doi{10.1287/opre.1060.0368}.

\bibitem[Alshiekh et~al.(2018)Alshiekh, Bloem, Ehlers, K{\"o}nighofer, Niekum,
  and Topcu]{E4CTRL03}
Mohammed Alshiekh, Roderick Bloem, Ruediger Ehlers, Bettina K{\"o}nighofer,
  Scott Niekum, and Ufuk Topcu.
\newblock Safe reinforcement learning via shielding.
\newblock In \emph{Proceedings of the AAAI Conference on Artificial
  Intelligence}, pages 2669--2678, 2018.

\bibitem[Ames et~al.(2019)Ames, Coogan, Egerstedt, Notomista, Sreenath, and
  Tabuada]{Ames2019ECC}
Aaron~D. Ames, Samuel Coogan, Magnus Egerstedt, Gennaro Notomista, Koushil
  Sreenath, and Paulo Tabuada.
\newblock Control barrier functions: Theory and applications.
\newblock In \emph{European Control Conference (ECC)}, pages 3420--3431, 2019.
\newblock \doi{10.23919/ECC.2019.8796030}.

\bibitem[Amos and Kolter(2017)]{E4L01}
Brandon Amos and J.~Zico Kolter.
\newblock {OptNet}: Differentiable optimization as a layer in neural networks.
\newblock In \emph{International Conference on Machine Learning (ICML)},
  volume~70, pages 136--145, 2017.

\bibitem[Balegas et~al.(2015)Balegas, Serra, Duarte, Ferreira, Rodrigues,
  Pregui{\c{c}}a, Shapiro, and Najafzadeh]{E4Escrow}
Valter Balegas, Diogo Serra, S{\'e}rgio Duarte, Carla Ferreira, Rodrigo
  Rodrigues, Nuno Pregui{\c{c}}a, Marc Shapiro, and Mahsa Najafzadeh.
\newblock Extending eventually consistent cloud databases for enforcing numeric
  invariants.
\newblock In \emph{Proceedings of the Tenth European Conference on Computer
  Systems (EuroSys)}, 2015.
\newblock \doi{10.1145/2741948.2741972}.

\bibitem[Banerjee et~al.(2024)Banerjee, Rahmani, Biswas, and Dillig]{E4P03}
Arko Banerjee, Kia Rahmani, Joydeep Biswas, and Isil Dillig.
\newblock Dynamic model predictive shielding for provably safe reinforcement
  learning.
\newblock In \emph{Advances in Neural Information Processing Systems
  (NeurIPS)}, 2024.

\bibitem[Brosowsky et~al.(2020)Brosowsky, D{\"u}nkel, Slieter, and
  Z{\"o}llner]{E4L02}
Mathis Brosowsky, Olaf D{\"u}nkel, Daniel Slieter, and Marius Z{\"o}llner.
\newblock Sample-specific output constraints for neural networks.
\newblock \emph{arXiv preprint arXiv:2003.10258}, 2020.

\bibitem[Chen et~al.(2021)Chen, Donti, Baker, Kolter, and Berg{\'e}s]{E4P10}
Bingqing Chen, Priya~L. Donti, Kyri Baker, J.~Zico Kolter, and Mario
  Berg{\'e}s.
\newblock Enforcing policy feasibility constraints through differentiable
  projection for energy optimization.
\newblock In \emph{Proceedings of the Twelfth ACM International Conference on
  Future Energy Systems (e-Energy)}, pages 199--210, 2021.
\newblock \doi{10.1145/3447555.3464874}.

\bibitem[Donti et~al.(2021)Donti, Rolnick, and Kolter]{Donti2021DC3}
Priya~L. Donti, David Rolnick, and J.~Zico Kolter.
\newblock {DC3}: A learning method for optimization with hard constraints.
\newblock In \emph{International Conference on Learning Representations
  (ICLR)}, 2021.

\bibitem[Evans et~al.(2022)Evans, Tindemans, and Angeli]{E4E01}
Michael~P. Evans, Simon~H. Tindemans, and David Angeli.
\newblock Flexibility framework with recovery guarantees for aggregated energy
  storage devices.
\newblock \emph{IEEE Transactions on Smart Grid}, 13\penalty0 (5):\penalty0
  3519--3531, 2022.
\newblock \doi{10.1109/TSG.2022.3173900}.

\bibitem[Fisac et~al.(2019)Fisac, Akametalu, Zeilinger, Kaynama, Gillula, and
  Tomlin]{Fisac2019TAC}
Jaime~F. Fisac, Anayo~K. Akametalu, Melanie~N. Zeilinger, Shahab Kaynama,
  Jeremy~H. Gillula, and Claire~J. Tomlin.
\newblock A general safety framework for learning-based control in uncertain
  robotic systems.
\newblock \emph{IEEE Transactions on Automatic Control}, 64\penalty0
  (7):\penalty0 2737--2752, 2019.
\newblock \doi{10.1109/TAC.2018.2876389}.

\bibitem[Ghosh et~al.(2025)Ghosh, Khurram, Cortes-Aguirre, Kleissl, and
  Martinez]{E4P08}
Avik Ghosh, Adil Khurram, Cristian Cortes-Aguirre, Jan Kleissl, and Sonia
  Martinez.
\newblock Baseline-improved economic model predictive control for optimal
  microgrid dispatch.
\newblock \emph{arXiv preprint arXiv:2506.22406}, 2025.

\bibitem[Gros and Zanon(2020)]{E4P04}
Sebastien Gros and Mario Zanon.
\newblock Data-driven economic {NMPC} using reinforcement learning.
\newblock \emph{IEEE Transactions on Automatic Control}, 65\penalty0
  (2):\penalty0 636--648, 2020.
\newblock \doi{10.1109/TAC.2019.2913768}.

\bibitem[Hsu et~al.(2024)Hsu, Hu, and Fisac]{Hsu2024SafetyFilter}
Kai-Chieh Hsu, Haimin Hu, and Jaime~F. Fisac.
\newblock The safety filter: A unified view of safety-critical control in
  autonomous systems.
\newblock \emph{Annual Review of Control, Robotics, and Autonomous Systems},
  7:\penalty0 47--72, 2024.

\bibitem[Kim et~al.(2017)Kim, Sadraddini, Belta, Arcak, and Seshia]{E4C8}
Eric~S. Kim, Sadra Sadraddini, Calin Belta, Murat Arcak, and Sanjit~A. Seshia.
\newblock Dynamic contracts for distributed temporal logic control of traffic
  networks.
\newblock In \emph{IEEE Conference on Decision and Control (CDC)}, pages
  3640--3645, 2017.
\newblock \doi{10.1109/CDC.2017.8264194}.

\bibitem[Li et~al.(2023)Li, Kolouri, and Mohammadi]{E4L04}
Meiyi Li, Soheil Kolouri, and Javad Mohammadi.
\newblock Learning to solve optimization problems with hard linear constraints.
\newblock In \emph{Proceedings of the AAAI Conference on Artificial
  Intelligence}, 2023.

\bibitem[Lin and Bitar(2020)]{E4T01}
Weixuan Lin and Eilyan Bitar.
\newblock Design of robust decentralized controllers via assume-guarantee
  contracts.
\newblock \emph{arXiv preprint arXiv:2012.03328}, 2020.

\bibitem[Markgraf et~al.(2025)Markgraf, Sawant, Krasowski, Sch{\"a}fer, Gros,
  and Althoff]{E4P02}
Hannah Markgraf, Shambhuraj Sawant, Hanna Krasowski, Lukas Sch{\"a}fer,
  Sebastien Gros, and Matthias Althoff.
\newblock Safe reinforcement learning using action projection: Safeguard the
  policy or the environment?
\newblock \emph{arXiv preprint arXiv:2509.12833}, 2025.

\bibitem[Melcer et~al.(2022)Melcer, Amato, and Tripakis]{E4C5}
Daniel Melcer, Christopher Amato, and Stavros Tripakis.
\newblock Shield decentralization for safe multi-agent reinforcement learning.
\newblock In \emph{Advances in Neural Information Processing Systems
  (NeurIPS)}, volume~35, pages 13367--13379, 2022.

\bibitem[Min and Azizan(2025)]{E4L06}
Youngjae Min and Navid Azizan.
\newblock {HardNet}: Hard-constrained neural networks with universal
  approximation guarantees.
\newblock In \emph{International Conference on Learning Representations
  (ICLR)}, 2025.

\bibitem[Mueller et~al.(2019)Mueller, Woerner, and Lygeros]{E4E05}
Fabian~L. Mueller, Stefan Woerner, and John Lygeros.
\newblock Unlocking the potential of flexible energy resources to help balance
  the power grid.
\newblock \emph{IEEE Transactions on Smart Grid}, 10\penalty0 (5):\penalty0
  5212--5222, 2019.
\newblock \doi{10.1109/TSG.2018.2878998}.

\bibitem[Muntwiler et~al.(2020)Muntwiler, Wabersich, Carron, and
  Zeilinger]{E4CTRL01}
Simon Muntwiler, Kim~P. Wabersich, Andrea Carron, and Melanie~N. Zeilinger.
\newblock Distributed model predictive safety certification for learning-based
  control.
\newblock \emph{IFAC-PapersOnLine}, 53\penalty0 (2):\penalty0 5258--5265, 2020.
\newblock \doi{10.1016/j.ifacol.2020.12.1205}.

\bibitem[{\"O}zt{\"u}rk et~al.(2024){\"O}zt{\"u}rk, Faulwasser, Worthmann,
  Prei{\ss}inger, and Rheinberger]{E4E07}
Emrah {\"O}zt{\"u}rk, Timm Faulwasser, Karl Worthmann, Markus Prei{\ss}inger,
  and Klaus Rheinberger.
\newblock Alleviating the curse of dimensionality in minkowski sum
  approximations of storage flexibility.
\newblock \emph{IEEE Transactions on Smart Grid}, 15\penalty0 (6):\penalty0
  5733--5743, 2024.
\newblock \doi{10.1109/TSG.2024.3420156}.

\bibitem[Riverso et~al.(2013)Riverso, Farina, and Ferrari-Trecate]{E4CTRL05}
Stefano Riverso, Marcello Farina, and Giancarlo Ferrari-Trecate.
\newblock Plug-and-play decentralized model predictive control for linear
  systems.
\newblock \emph{IEEE Transactions on Automatic Control}, 58\penalty0
  (10):\penalty0 2608--2614, 2013.
\newblock \doi{10.1109/TAC.2013.2254641}.

\bibitem[Tordesillas et~al.(2023)Tordesillas, Klemm, How, and Hutter]{E4L05}
Jesus Tordesillas, Victor Klemm, Jonathan~P. How, and Marco Hutter.
\newblock {RAYEN}: Imposition of hard convex constraints on neural networks.
\newblock \emph{arXiv preprint arXiv:2307.08336}, 2023.

\bibitem[Wabersich and Zeilinger(2021)]{E4CTRL02}
Kim~Peter Wabersich and Melanie~N. Zeilinger.
\newblock A predictive safety filter for learning-based control of constrained
  nonlinear dynamical systems.
\newblock \emph{Automatica}, 129:\penalty0 109597, 2021.
\newblock \doi{10.1016/j.automatica.2021.109597}.

\bibitem[Xiao et~al.(2023)Xiao, Lyu, and Dolan]{E4C7}
Wenli Xiao, Yiwei Lyu, and John Dolan.
\newblock Model-based dynamic shielding for safe and efficient multi-agent
  reinforcement learning.
\newblock \emph{arXiv preprint arXiv:2304.06281}, 2023.

\bibitem[Xie and Chen(2025)]{E4E02}
Rui Xie and Yue Chen.
\newblock Multistage robust optimization for time-decoupled power flexibility
  aggregation with energy storage.
\newblock \emph{arXiv preprint arXiv:2508.14477}, 2025.

\bibitem[Zheng et~al.(2021)Zheng, Shi, Ratliff, and Zhang]{E4L03}
Liyuan Zheng, Yuanyuan Shi, Lillian~J. Ratliff, and Baosen Zhang.
\newblock Safe reinforcement learning of control-affine systems with vertex
  networks.
\newblock In \emph{Proceedings of the 3rd Conference on Learning for Dynamics
  and Control (L4DC)}, volume 144, pages 336--347, 2021.

\end{thebibliography}

\appendix

\section{Complete Mathematical Proofs and Counterexamples}
\label{app:proofs}

\subsection{Proof of Proposition~\ref{prop:hull} and Cross-Zero Concavity Counterexample}
On a single sign sequence $s\in\{-1,+1\}^{T-t}$, the energy update \eqref{eq:energy} reduces to an affine map using either $\eta_i$ or $\eta_i^{-1}$ at each interval (and both endpoint affine inequalities when $\eta_i$ is represented as a rational bracket $[\underline{\eta}_i,\overline{\eta}_i]$). Power bounds, box energy bounds, terminal recovery floors $e_{i,T}\ge e_i^*$, nonpositive delivery-window restrictions, minimum delivered volume $-\Delta\sum_{\tau=a_o}^{b_o-1}p_{i,\tau}\ge q_o$, and robust shared rows $H_r p_i + H_r\hat d_i + |H_r|\epsilon_i \le \beta_{i,r}$ are therefore affine inequalities $A_r p_i \le b_r$ on the polytope $\poly_s(z_t)$. Evaluating any affine left-hand side at $p=\sum_{k=0}^{K-1} w_k v^{(k)}$ ($w_k\ge 0, \sum_k w_k=1$) yields $\sum_k w_k (A_r v^{(k)}) \le \sum_k w_k b_r = b_r$. Executing the first action coordinate $p_t$ and observing realized demand $d_t\in[\hat d_t-\epsilon_t,\hat d_t+\epsilon_t]$ updates $e_{t+1}$, subtracts delivered service and realized peak/import terms into $z_{t+1}$, and eliminates prefix uncertainty at step $t$ since $|H_{r,t}|(d_t-\hat d_t)\le |H_{r,t}|\epsilon_t$, leaving the truncated suffix $p_{t+1:T-1}$ feasible for $\poly_{s_{t+1:T-1}}(z_{t+1})$. \hfill $\square$

\paragraph{Explicit cross-zero concavity counterexample.}
Set $E_i^{\max}=1$, $e_0=1$, $e_T^*=0.99$, $\Delta=1$, $d=0$, and $\rho=0.25$ ($\eta_i=\sqrt{0.25}=0.5$, discharge multiplier $\eta_i^{-1}=2$). Consider two three-step trajectories sharing a negative initial action: $p=(-0.2,-0.1,1.1998)$ and $q=(-0.1,0.3998,0)$. Evaluating \eqref{eq:energy} yields terminal energies $e_3(p)=1-2(0.2)-2(0.1)+0.5(1.1998)=0.9999\in[0.99,1]$ and $e_3(q)=1-2(0.1)+0.5(0.3998)=0.9999\in[0.99,1]$, with intermediate states strictly inside $[0,1]$. Their midpoint $m=(p+q)/2=(-0.15,0.1499,0.5999)$ reaches $e_1(m)=0.70$, $e_2(m)=0.77495$, and $e_3(m)=0.70+0.5(0.1499+0.5999)=1.0749>E_i^{\max}=1$, violating upper capacity despite valid endpoints and negative first actions. Conditioning on uniform future sign assignments removes all cross-sign kinks.

\subsection{Proof of Theorem~\ref{thm:decomp}}
Because $\tube\subseteq\poly_s\subseteq\mathcal{F}$ and $p_\pi\in\tube$, monotonicity of infima over nested domains implies $J_{\mathcal{F}}^*\le J_{\poly_s}^*\le J_{\tube}^*\le J(p_\pi)$. Adding and subtracting $J_{\poly_s}^*$ and $J_{\tube}^*$ gives the telescoping identity \eqref{eq:loss} with three nonnegative components $\Delta_{\rm mode}, \Delta_{\rm geom}, \Delta_{\rm opt}\ge 0$. Enlarging the vertex basis along $\tube_2\subseteq\tube_4\subseteq\tube_6\subseteq\tube_8$ preserves inclusion $\tube_K\subseteq\tube_{K'}$ for $K'>K$, ensuring $J_{\tube_K}^*\ge J_{\tube_{K'}}^*$. Given certified primal upper bounds and dual lower bounds $L_D\le J_D^*\le U_D$ over $D\in\{\mathcal{F},\poly_s,\tube\}$, interval arithmetic bounds $\Delta_{\rm mode}\in[\max(0,L_{\poly_s}-U_{\mathcal{F}}),\,U_{\poly_s}-L_{\mathcal{F}}]$, $\Delta_{\rm geom}\in[\max(0,L_{\tube}-U_{\poly_s}),\,U_{\tube}-L_{\poly_s}]$, and $\Delta_{\rm opt}\in[\max(0,J(p_\pi)-U_{\tube}),\,J(p_\pi)-L_{\tube}]$. \hfill $\square$

\subsection{Proofs of Lemma~\ref{lem:envelope} and Theorem~\ref{thm:budget}}
In \eqref{eq:cost}, net building import $g_{i,\tau}=d_{i,\tau}+p_{i,\tau}$ enters $\pos{g_{i,\tau}}-0.4\pos{-g_{i,\tau}}$ with slope $+1$ on $g_{i,\tau}>0$ and $+0.4$ on $g_{i,\tau}<0$ (multiplied by $\pi_\tau\ge 0$), and enters $0.15[\max_{\tau\ge t}\sum_i\pos{g_{i,\tau}}-P_{t-1}]_+$ nondecreasingly, whereas battery wear and quadratic smoothing are independent of $d$. Hence $d=\hat d+\epsilon$ maximizes \eqref{eq:cost} componentwise over $[\hat d-\epsilon,\hat d+\epsilon]$. For Theorem~\ref{thm:budget}, rearranging \eqref{eq:bellman} as $c_t\le U_t(z_t)-U_{t+1}(z_{t+1})+\varepsilon_t$ and summing from $t=0$ to $T-1$ telescopes consecutive continuation terms to $U_0(z_0)-U_T(z_T)$ plus bounded update increments $U_u^{\rm new}-U_u^{\rm old}\le \delta_u$ at intervention epochs $u\in\mathcal{U}$; since $U_T=0$, $\sum_{t=0}^{T-1}c_t \le U_0(z_0)+\sum_{t=0}^{T-1}\varepsilon_t+\sum_{u\in\mathcal{U}}\delta_u$. \hfill $\square$

\subsection{Proofs of Proposition~\ref{prop:product}, Theorem~\ref{thm:width}, and Dual QP Lower Certificate}
Under \eqref{eq:robustrow} and $\sum_{i=1}^N\beta_i\le b$, summing across $i$ yields $\sum_i H_r(p_i+d_i)\le \sum_i(H_r p_i + H_r\hat d_i+|H_r|\epsilon_i)\le b_r$ for every $d\in\prod_i[\hat d_i-\epsilon_i,\hat d_i+\epsilon_i]$. Under local peak caps $\bar d_{i,\tau}+p_{i,\tau}\le h_i$ ($h_i\ge 0$), $\pos{g_{i,\tau}}\le\pos{\bar d_{i,\tau}+p_{i,\tau}}\le h_i$, so $0.15[\max_{\tau\ge t}\sum_i\pos{g_{i,\tau}}-P_{t-1}]_+\le 0.15[\sum_i h_i-P_{t-1}]_+$. Adding the affine upper-secant majorants $M_i(p_i)\le u_i$ for tariff, throughput, and slew terms yields $\cost_t(p;d,z_t)\le U^{\rm prod}$. For Theorem~\ref{thm:width}, monotonicity of $W_j(u)$ follows from $\mathcal{A}(u)\subseteq\mathcal{A}(u')$ for $u\le u'$. By convexity of $\poly$ and $F$, $(1-\lambda)\mathcal{A}(u)+\lambda\mathcal{A}(v)\subseteq\mathcal{A}((1-\lambda)u+\lambda v)$ for all $\lambda\in[0,1]$, so the directional support functions $h_{\mathcal{A}(u)}(\pm e_j)=\max_{p\in\mathcal{A}(u)}(\pm p_j)$ are concave in $u$; their sum $W_j(u)=h_{\mathcal{A}(u)}(e_j)+h_{\mathcal{A}(u)}(-e_j)$ is therefore concave. Finally, within any fixed-sign cell $\poly_s$, epigraph reformulation yields a convex QP $\min \tfrac12 x^\top Qx + c^\top x + c_0$ subject to $Ax\le b, Ex=d$ ($Q\succeq 0$); for dual multipliers $\lambda\ge 0$ and $\nu$ with $r=c+A^\top\lambda+E^\top\nu\in\operatorname{range}(Q)$, weak duality certifies $L = c_0 - b^\top\lambda - d^\top\nu - \tfrac12 r^\top Q^\dagger r + \min_{x\in[l,u]} r_{\rm err}^\top x \le f^*$. \hfill $\square$

\subsection{Proof of Proposition~\ref{prop:compression}}
Consider one active battery with $E^{\max}=1, e_0=1, e_T^*=1, \eta=0.9$, $T=8$, $|p_\tau|\le 1/\eta$, demand $d=0$, and pre-existing peak $P_{t-1}>1/\eta$. Let tariffs be $\pi_1=0$, $\pi_3=0.1$, $\pi_5=10$ (all other slots $0$), and suppose an order arrives paying $V=5$ to deliver $q=\eta$ during slot $1$. State~A (remaining charging quota $1/\eta$ exclusively at $\tau=3$) and State~B (remaining charging quota $1/\eta$ exclusively at $\tau=5$) have identical clock, SoC ($1$), active orders, aggregate remaining charging quota ($1/\eta$), prices, and arriving request. Rejecting incurs $0$ incremental cost; accepting requires recharging $1/\eta$ in slot $3$ (A) or slot $5$ (B), incurring identical wear-plus-smoothing cost $k=0.02(\eta+\eta^{-1})+0.01(\eta^2+\eta^{-2})$ and total incremental costs $c_A=0.1/\eta+k < 5$ versus $c_B=10/\eta+k > 5$. Thus Accept is uniquely optimal in A and Reject in B. Any randomized rule observing only the common scalar summary accepts both with probability $\rho\in[0,1]$, suffering worst-state regret $\max\{(1-\rho)(5-c_A),\,\rho(c_B-5)\}\ge \frac{(5-c_A)(c_B-5)}{c_B-c_A}>0$, and exact uniform-prior regret $1414511/2187000\approx \$0.646781$ across $100$ benchmark states where the time-resolved witness achieves $0$ regret and $100\%$ accuracy. \hfill $\square$

\section{Extended Empirical Benchmarks and Resource Ledgers}
\label{app:extended}

Tables~\ref{tab:app-ctrl} and \ref{tab:app-res} report extended out-of-sample confirmation cohorts ($N\in\{4,8\}$), secondary scale-up cohorts ($N=17$), the $588$-case universal secant-envelope threshold scan, audited $2{,}880$-branch policy hot-swap interventions, and the unified confirmation CPU and logical-payload resource ledger across all four closed-loop tasks.

\begin{labtable}[!htb]{Extended control navigation cohorts (Confirmation $N\in\{4,8\}$, Secondary $N=17$) and $588$-case universal cost-envelope threshold scan (costs in USD/day). $^\dagger$Conditional means over completed QP runs ($57.3\%$ stall at Conf.\ $N=4$, $78.0\%$ at Conf.\ $N=8$, $96.25\%$ at Sec.\ $N=17$).}{tab:app-ctrl}{Lrrrr}
\labh{Cohort / Interface or Envelope Slack} & \labh{Complete} & \labh{Cost / UB} & \labh{Excess / Width} & \labh{P95 Ratio} \\\labheadrule
Conf.\ $N=4$: 20-step / 6-Vertex Simplex & $600 / 600$ & $18.112$ & $+0.839$ & $0.210$ \\\labrowrule
Conf.\ $N=4$: Full Obs / 6-Vertex Simplex & $600 / 600$ & $18.237$ & $+0.964$ & $0.368$ \\\labrowrule
Conf.\ $N=4$: Diff.\ Projection (PROF) & $600 / 600$ & $19.362$ & $+2.089$ & $0.442$ \\\labrowrule
Conf.\ $N=4$: Interior-Point Simplex QP & $256 / 600$ & $19.652^\dagger$ & $-0.302^\dagger$ & $0.230^\dagger$ \\\labrowrule
Conf.\ $N=8$: 20-step / 6-Vertex Simplex & $600 / 600$ & $28.770$ & $+2.205$ & $0.219$ \\\labrowrule
Conf.\ $N=8$: Full Obs / 1D Backup Segment & $600 / 600$ & $30.482$ & $+3.917$ & $0.290$ \\\labrowrule
Conf.\ $N=8$: Interior-Point Simplex QP & $132 / 600$ & $29.240^\dagger$ & $-0.716^\dagger$ & $0.308^\dagger$ \\\labrowrule
Sec.\ $N=17$: 20-step / 6-Vertex Simplex & $2{,}800 / 2{,}800$ & $86.644$ & $+3.290$ & $0.154$ \\\labrowrule
Sec.\ $N=17$: Full Obs / 1D Backup Segment & $2{,}800 / 2{,}800$ & $90.271$ & $+6.916$ & $0.164$ \\\labrowrule
Sec.\ $N=17$: Subgradient-8 & $2{,}800 / 2{,}800$ & $93.831$ & $+10.476$ & $0.163$ \\\labrowrule
Sec.\ $N=17$: Interior-Point Simplex QP & $105 / 2{,}800$ & $87.667^\dagger$ & $-1.501^\dagger$ & $0.256^\dagger$ \\\labrowrule
Universal Scan ($\delta=5\%$, $N{=}4/8$ vs.\ $17$) & $12/384,\; 55/204$ & $30.26 / 31.75$ & $0.031 / 0.220$ & \textemdash \\\labrowrule
Universal Scan ($\delta=10\%$, $N{=}4/8$ vs.\ $17$) & $230/384,\; 203/204$ & $20.41 / 26.36$ & $0.567 / 0.987$ & \textemdash \\\labrowrule
Universal Scan ($\delta=20\%$, $N{=}4/8$ vs.\ $17$) & $384/384,\; 204/204$ & $17.94 / 26.33$ & $1.000 / 1.000$ & \textemdash \\
\end{labtable}

\begin{labtable}[!htb]{Audited $2{,}880$-branch policy hot-swap savings and unified cross-task confirmation resource ledger (operation CPU and UTF-8 JSON logical message payload). Incremental escrow verification medians are $5.55\text{ ms}$ ($N=17,K=2$) and $5.81\text{ ms}$ ($K=4$) versus $27.73\text{--}27.84\text{ ms}$ full recomputation ($5.70\text{--}11.10\text{ ms}$ versus $114.94\text{--}115.09\text{ ms}$ at synthetic $N=68$).}{tab:app-res}{Lrrrr}
\labh{Task Domain / Method} & \labh{Sample / Status} & \labh{Economic Metric} & \labh{CPU (s)} & \labh{Payload (kbit)} \\\labheadrule
Hot-Swap: Tube-SAC (Normalized) & $2{,}880/2{,}880$ ($100\%$) & $-0.104$ $[-0.115,-0.093]$ & \textemdash & \textemdash \\\labrowrule
Hot-Swap: Tube-PPO (Normalized) & $2{,}880/2{,}880$ ($100\%$) & $-0.073$ $[-0.087,-0.061]$ & \textemdash & \textemdash \\\labrowrule
Hot-Swap: Cost-MILP Reference & $2{,}880/2{,}880$ ($100\%$) & $+0.057$ $[+0.051,+0.064]$ & \textemdash & \textemdash \\\labrowrule
Control: Full-Horizon MILP & $1{,}200/1{,}200$ & $\$27.19$/day oracle & $2.355$ & $1{,}208$ \\\labrowrule
Control: 20-step / 6-Vertex & $1{,}200/1{,}200$ & $+\$1.09$/day excess & $1.995$ & $4{,}172$ \\\labrowrule
Control: Full Obs / 6-Vertex & $1{,}200/1{,}200$ & $+\$1.14$/day excess & $2.093$ & $6{,}785$ \\\labrowrule
Control: Interior-Point QP & $388/1{,}200$ ($812$ stall) & \textemdash & $1.698$ & $3{,}732$ \\\labrowrule
Escrow: Peak-Blind Swaps & $2{,}400/2{,}400$ & $-\$5.86$ cumulative & $1.528$ & $1{,}920$ \\\labrowrule
Escrow: Peak-Consistent Ledger & $2{,}400/2{,}400$ & $+\$1{,}269.21$ cumulative & $7.830$ & $15{,}232$ \\\labrowrule
Shock Recert.: Central MILP & $1{,}080/1{,}080$ & $\$21.91$/day oracle & $2.848$ & $1{,}534$ \\\labrowrule
Shock Recert.: Safety-Only & $1{,}021/1{,}080$ ($94.5\%$) & $+\$0.113$/day excess & $2.277$ & $2{,}349$ \\\labrowrule
Shock Recert.: Perf.-Bounded & $1{,}021/1{,}080$ ($94.5\%$) & $+\$0.111$/day excess & $2.782$ & $2{,}349$ \\\labrowrule
Admission: Myopic Online MILP & $1{,}200/1{,}200$ ($26$ calls) & $-\$9.30$/day net return & $80.385$ & $141{,}741$ \\\labrowrule
Admission: Water-Fill + Score & $1{,}200/1{,}200$ ($0$ calls) & $-\$23.12$/day net return & $3.650$ & $1{,}037{,}527$ \\\labrowrule
Admission: Periodic MILP ($2\times$) & $1{,}200/1{,}200$ ($2$ calls) & $-\$16.71$/day net return & $21.662$ & $1{,}096{,}217$ \\
\end{labtable}

\end{document}